\documentclass[11pt]{article}

\usepackage[top=1.0in,bottom=1.0in,left=1.0in,right=1.0in]{geometry}
\usepackage[T1]{fontenc}
\usepackage[utf8]{inputenc}
\usepackage{times}
\usepackage{microtype}
\usepackage{setspace}
\usepackage[numbers,sort&compress]{natbib}
\usepackage{amsmath,amssymb}
\usepackage{booktabs}
\usepackage{graphicx}
\usepackage{xcolor}
\usepackage{fancyhdr}
\usepackage{caption}
\usepackage{titlesec}

\definecolor{linknavy}{HTML}{1A3A6B}
\definecolor{headgray}{HTML}{4A4A4A}

\usepackage[
  bookmarks=true,
  colorlinks=true,
  linkcolor=linknavy,
  citecolor=linknavy,
  urlcolor=linknavy
]{hyperref}

\titleformat{\section}
  {\large\bfseries}
  {\thesection}
  {0.75em}{}
\titleformat{\subsection}
  {\normalsize\bfseries}
  {\thesubsection}
  {0.65em}{}
\titleformat{\paragraph}[runin]
  {\normalsize\bfseries}
  {}{0pt}{}[.]
\titlespacing*{\section}{0pt}{14pt plus 3pt minus 2pt}{5pt plus 2pt}
\titlespacing*{\subsection}{0pt}{10pt plus 2pt minus 2pt}{4pt plus 1pt}
\titlespacing*{\paragraph}{0pt}{6pt plus 2pt minus 1pt}{0.6em}

\renewcommand{\arraystretch}{1.10}

\makeatletter
\renewcommand{\maketitle}{%
  \thispagestyle{plain}
  \begin{center}
    \rule{\linewidth}{1.5pt}\par\vspace{10pt}
    {\LARGE\bfseries \@title \par}\vspace{8pt}
    \rule{\linewidth}{0.6pt}\par\vspace{10pt}
    {\normalsize \@author \par}
  \end{center}
  \vspace{6pt}
}
\makeatother

\renewenvironment{abstract}{%
  \begin{center}
    {\normalsize\bfseries Abstract}
  \end{center}
  \vspace{-4pt}
  \begin{list}{}{%
    \setlength{\leftmargin}{0.40in}%
    \setlength{\rightmargin}{0.40in}%
    \setlength{\topsep}{0pt}%
  }%
  \item\relax\small\noindent\ignorespaces
}{%
  \end{list}
  \vspace{8pt}
}

\makeatletter
\newcommand\blfootnote[1]{%
  \begingroup
  \renewcommand\@makefntext[1]{\noindent ##1}%
  \renewcommand\thefootnote{}%
  \def\theHfootnote{correspondence}%
  \footnotetext{#1}%
  \endgroup
}
\makeatother

\begin{document}

\title{From Episodic to Continual Robot-Use Agents\\for Long-Horizon Mobile Manipulation}

\author{Chenxin~Ma$^{1,2,*}$,\quad Xin~Liu$^{2,*\dagger}$,\quad Hao~Jing$^{1,2}$,\quad Zhihao~Zhang$^{1,2}$,\quad Zeyu~Zhang$^{2}$,\quad Ziyuan~Jiao$^{1,2}$\\[0.5em]
{\normalsize $^1$Beihang University \quad $^2$Beijing Institute for General Artificial Intelligence}\\[0.3em]
{\small $^*$Core contributors \quad $^\dagger$Project lead}%
}

\maketitle

\blfootnote{Correspondence: \href{mailto:yvaineliu.ix@gmail.com}{\texttt{yvaineliu.ix@gmail.com}}.}

\begin{abstract}
General-purpose robot-use agents (RUAs) offer a flexible way to perform mobile manipulation by composing perception and control skills through tool interfaces without task-specific pipelines. However, conventional RUAs remain episodic: turn-based, request--response interaction decouples agent reasoning from continuous perception, asynchronous execution, and persistent physical state. When sequential mobile manipulation tasks arrive online without prior knowledge of future goals, this mismatch causes excessive decision overhead, redundant physical travel, and cross-task failures. To move from episodic to continual RUAs without changing the model or robot executor, we identify complementary roles of interaction continuity and persistent experience reuse in reducing agent-side overhead and improving physical execution efficiency. We realize both through a \emph{persistent agent--robot runtime} that couples shared spatial access, agent-directed proactive coordination, and evidence-backed memory over a common world state. Across three scenes with eight sequentially issued tasks each, our runtime raises completion from 91.7\% to 99.2\% while cutting responses by 62.3\%, tokens by 77.9\%, and travel by 27.5\% over conventional tool use. Under fresh-session resets, our memory backend reaches 95.0\% completion (vs.\ 85.0\% and 87.5\% with adapted 3D-Mem and DovSG backends) while cutting travel by 25.3\%--25.8\% and tokens by 27.2\%--36.1\%, and shows initial transfer to multi-target lifelong navigation on HabitatGS.
\end{abstract}

\section{Introduction}
\label{sec:intro}

Recent advances in foundation models have enabled robot-use agents (RUAs) to tackle open-ended mobile manipulation by composing modular perception and control skills via executable code or tool calls~\citep{liang2022codeaspolicies,fu2026capx,yuan2026unirobotagent,si2026pyrualean,si2026pyruacoder,guo2026fastrua}. In conventional request--response interfaces, however, agent operation remains \emph{episodic}: the agent observes the physical world only through isolated turn-boundary tool outputs, leaving visual observations during motion and state changes between tool calls unrecorded. Recent streaming RUAs have advanced real-time interaction through continuous visual feedback~\citep{dagroup2026pyruaskydive} and overlapping model inference with robot execution~\citep{zhang2026pyruaduplex,yao2026streamrua}. In long-horizon settings, however, continuously processing incoming observations can incur substantial inference costs, while limiting the agent's context risks discarding information relevant to future tasks. Continual robot use calls for decoupling physical interaction and experience accumulation from the temporal structure of agent reasoning. This need is particularly evident in long-horizon mobile manipulation in unknown environments, where sequential tasks arrive online without physical resets or knowledge of future goals. A robot asked to put a cola can on a table and later place a phone beside it must recover both the cola's updated location and an incidental glimpse of the phone acquired during earlier motion. Such tasks require the agent to reuse past observations while accounting for changes induced by its own actions.

\begin{figure}[htbp]
\centering
\includegraphics[width=\textwidth]{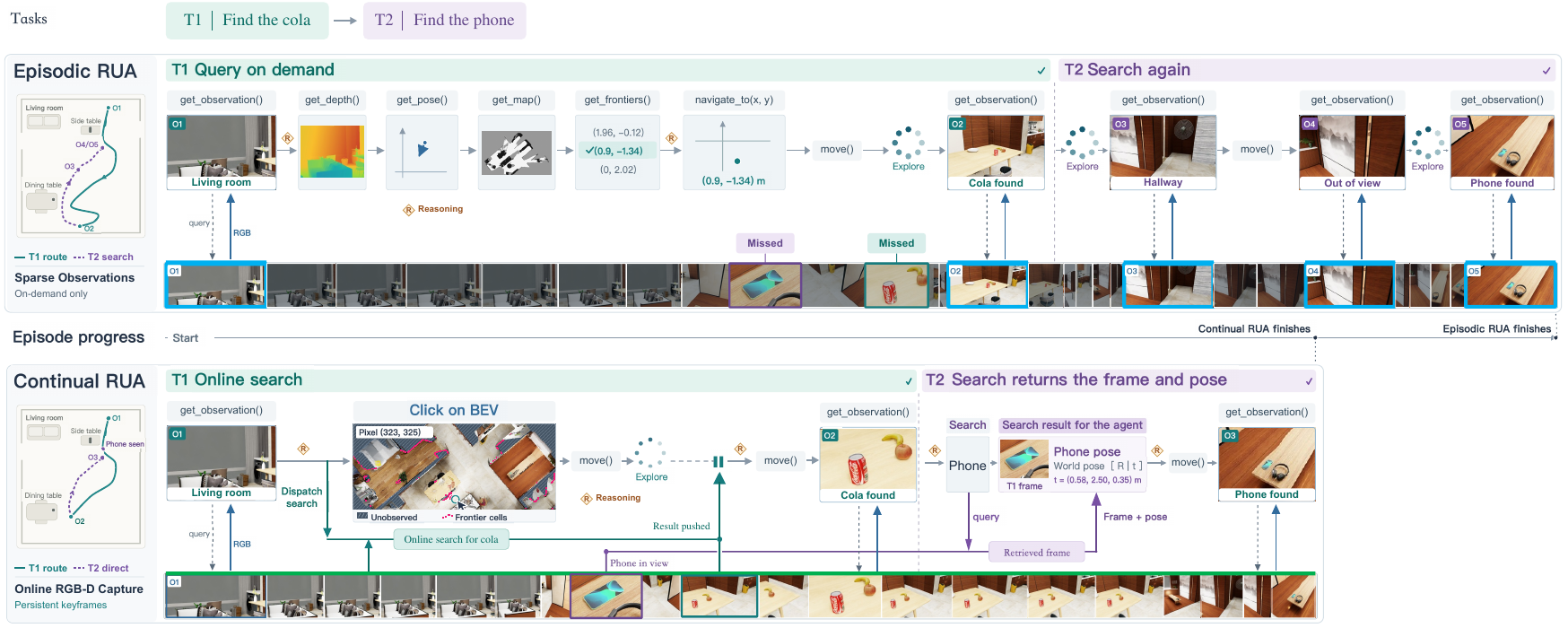}
\caption{\textbf{Episodic vs.\ continual robot-use agents (\texttt{T1: Find the cola} $\to$ \texttt{T2: Find the phone}).} \emph{Top (Episodic RUA).} Fragmented tool interactions miss incidental observations during motion, forcing renewed exploration in T2. \emph{Bottom (Continual RUA).} Shared spatial access and proactive coordination support exploration in T1 while the runtime continuously records visual evidence. In T2, the agent retrieves the earlier phone observation and its 3D location for direct navigation.}
\label{fig:teaser}
\end{figure}

Underlying these challenges is a fundamental systems mismatch. \emph{Conventional agent interactions are turn-driven, query-gated, and session-scoped, whereas robots perceive continuously, act asynchronously, and modify their surroundings}. As illustrated in Fig.~\ref{fig:teaser}, this mismatch manifests in three coupled forms of discontinuity. (1) \emph{Spatial discontinuity} arises when independent tools expose disconnected maps, observations, and coordinates, requiring repeated spatial grounding. (2) \emph{Execution discontinuity} arises when turn-based interaction forces repeated status queries and limits the agent's ability to monitor and respond to ongoing execution. (3) \emph{World-state discontinuity} arises when past observations become stale after manipulation or accumulated physical experience is lost across agent sessions.

To bridge this gap, we introduce \emph{Continual RUA}, a paradigm in which physical interaction and experience accumulation continue beyond individual reasoning turns and agent sessions. We realize this paradigm through a \textbf{persistent agent--robot runtime} that decouples intermittent agent reasoning from continuous execution, perception, and world-state maintenance. The runtime couples three complementary mechanisms over a shared world state. \emph{Shared spatial access} grounds inspection, localization, and navigation in a common spatial reference. \emph{Proactive coordination} enables asynchronous execution while keeping event registration and response within the agent's control loop. \emph{Evidence-backed memory} preserves visual observations and manipulation records for reuse as the physical world evolves.

Holding the reasoning model and robot executor fixed, we investigate what enables general-purpose RUAs to operate continually across tasks and sessions. We highlight three key findings:
\begin{itemize}
    \item \textbf{Interaction Continuity.} Shared spatial access and proactive coordination substantially reduce model responses and token consumption, with benefits observed both with and without persistent memory.
    \item \textbf{Persistent Experience Reuse.} Even with retained conversational context and a continuously updated spatial map, reusing visual observations and manipulation records further improves task completion and reduces physical travel, particularly for incidentally observed objects and states altered by earlier actions.
    \item \textbf{Cross-Session Continuity.} A persistent external world state enables agents to reuse physical experience after their conversation and workspace are reset. Task completion remains high after resets and improves further when the agent retains its context.
\end{itemize}

We evaluate Continual RUA through controlled ablations and fresh-session comparisons against adapted 3D-Mem~\citep{yang2025_3dmem} and DovSG~\citep{yan2025dovsg} backends in Isaac Sim, and further examine its transfer to multi-target lifelong navigation on HabitatGS~\citep{xia2026habitat}.

\section{Related Work}
\label{sec:related}

\subsection{Lifelong Navigation and Sequential Mobile Manipulation}
Experience reuse across successive goals is well established in embodied navigation. Whereas zero-shot semantic navigators such as VLFM~\citep{yokoyama2024vlfm} and MapNav~\citep{zhang2025mapnav} maintain per-episode value or semantic maps that reset across goals, lifelong navigation systems including GOAT~\citep{chang2023goat}, GOAT-Bench~\citep{khanna2024goatbench}, OVAL~\citep{pei2026oval}, and LifelongCrossNav~\citep{li2026lifelongcrossnav} retain spatial memory across sequential queries. Sequential mobile manipulation adds a harder state-tracking requirement: earlier actions relocate objects and alter destinations needed by later tasks, while future goals are undisclosed at observation time.

Beyond classical task and motion planning under partial observability~\citep{adubredu2021probabilistic}, recent mobile manipulation frameworks introduce task-filtered or state-aware scene graphs (MORE~\citep{mohammadi2025more}, MomaGraph~\citep{ju2026momagraph}), persistent humanoid memory (HomeBody~\citep{huh2026homebody}), and interaction-learned object memory (MessyMem~\citep{banwasi2026messymem}). Most closely, RoboCasa-Mem~\citep{chen2026robocasamem} benchmarks long-horizon mobile manipulation by separating environment memory from process memory under behavior-conditioned evaluation, paired with a hierarchical memory-augmented VLA policy (HMAP). In contrast to task-trained policies or task-filtered pipelines, we study how runtime-level spatial access, proactive coordination, and evidence-backed memory enable general-purpose, tool-using RUAs to operate across unknown task sequences and session resets with a fixed reasoning model and robot executor.

\subsection{Agent--Robot Harnesses and Feedback Loops}
Language and vision-language agents compose robotic skills through affordance selection (SayCan~\citep{ahn2022saycan}), program synthesis (Code as Policies~\citep{liang2022codeaspolicies}), and feedback-enabled function libraries~\citep{vemprala2024chatgptrobotics}. Recent RUA harnesses substantially strengthen \emph{within-task} grounding and closed-loop control: VIA~\citep{hu2026via} and CaP-X~\citep{fu2026capx} refine visual targets and coding abstractions, Agent as Policy~\citep{jia2026agentaspolicy} uses a coding agent directly as a closed-loop manipulation policy that revises code from execution feedback, Robo-Harness K1~\citep{li2026roboharness} exposes calibrated depth, region grounding, persistent visual anchors, and grasp proposals as perception tools, and uni-robot-agent~\citep{yuan2026unirobotagent} standardizes tool interfaces across open models. Parallel efforts organize agentic navigation and embodied runtimes in SuperNav~\citep{zhang2026supernav}, NavGPT-3~\citep{zhou2026navgpt3}, NavMCP~\citep{lei2026navmcp}, ETA~\citep{chen2026eta}, HoloAgent-0~\citep{zhou2026holoagent}, and ABot-AgentOS~\citep{tian2026abot}. While these harnesses improve per-task perception or code-level feedback, they largely remain episode-scoped or treat navigation, memory lookup, and manipulation as separate tool silos.

Execution feedback further governs agent overhead. Inner Monologue~\citep{huang2023innermonologue}, NavHarness~\citep{shi2026navharness}, and harness recovery studies~\citep{lai2026towardagentic} rely on turn-level verification or failure-triggered calls, whereas external monitors interrupt the agent from outside its control loop upon state changes (Liu et al.~\citep{liu2026proactiverobot}, Reasoning on Call~\citep{cen2026roc}, NavGPT-3~\citep{zhou2026navgpt3}). Our runtime instead provides \emph{agent-orchestrated proactive coordination}: the agent decides which asynchronous actions and memory searches to register, while the runtime pushes completion, failure, and search-match events linked to exact source frames across tasks and sessions.

\subsection{Spatial and Dynamic Memory}
Spatial memories differ sharply in how they index and update physical experience. Static spatial representations map queries through feature grids (VLMaps~\citep{huang2023vlmaps}), open-vocabulary 3D scene graphs (ConceptGraphs~\citep{gu2024conceptgraphs}), detector-clustered multi-view snapshots with VLM selection (3D-Mem~\citep{yang2025_3dmem}), or provenance-preserving place memories~\citep{anonymous2026openbeliefnav,xie2026naviagent}. To bound long-horizon growth, recent work explores task-driven granularity and selective retention (FOUND-IT~\citep{maggio2026foundit}, JITOMA~\citep{chang2026jitoma}, Worth Remembering~\citep{gorlo2026worth}, STaR~\citep{yuan2026star}) as well as compressed navigation context~\citep{wei2026memoryvln,sheng2026navjev,guo2026tmem,hu2026astranavmemory}.

Action-modified scenes motivate online semantic remapping (DualMap~\citep{jiang2025dualmap}), state--event separation (LT-Mem~\citep{lee2026ltmem}), planning memory (RoboMemory~\citep{lei2025robomemory}, MEMORA~\citep{yu2026memora}), policy-coupled keyframe memory (KEMO~\citep{zeng2026kemo}), local graph updates (DovSG~\citep{yan2025dovsg}), and VLM-updated instance keyframes (MessyMem~\citep{banwasi2026messymem}). Compared directly against our closest counterparts: 3D-Mem depends on detector-clustered category prefiltering that can miss small or unlabeled items; DovSG and MessyMem mediate recall through object-graph summaries whose label mismatches can cascade across tasks; and RoboCasa-Mem's HMAP couples structured memory to a trained VLA policy. Our runtime instead indexes raw RGB-D keyframes via global and crop embeddings alongside label-free BEV spatial lookup, attaches explicit manipulation operation links with geometric change annotations without discarding historical views, and couples retrieval directly to on-demand 3D localization and shared BEV navigation.

\section{Persistent Agent--Robot Runtime}
\label{sec:method}

\begin{figure}[htbp]
\centering
\includegraphics[width=0.95\textwidth]{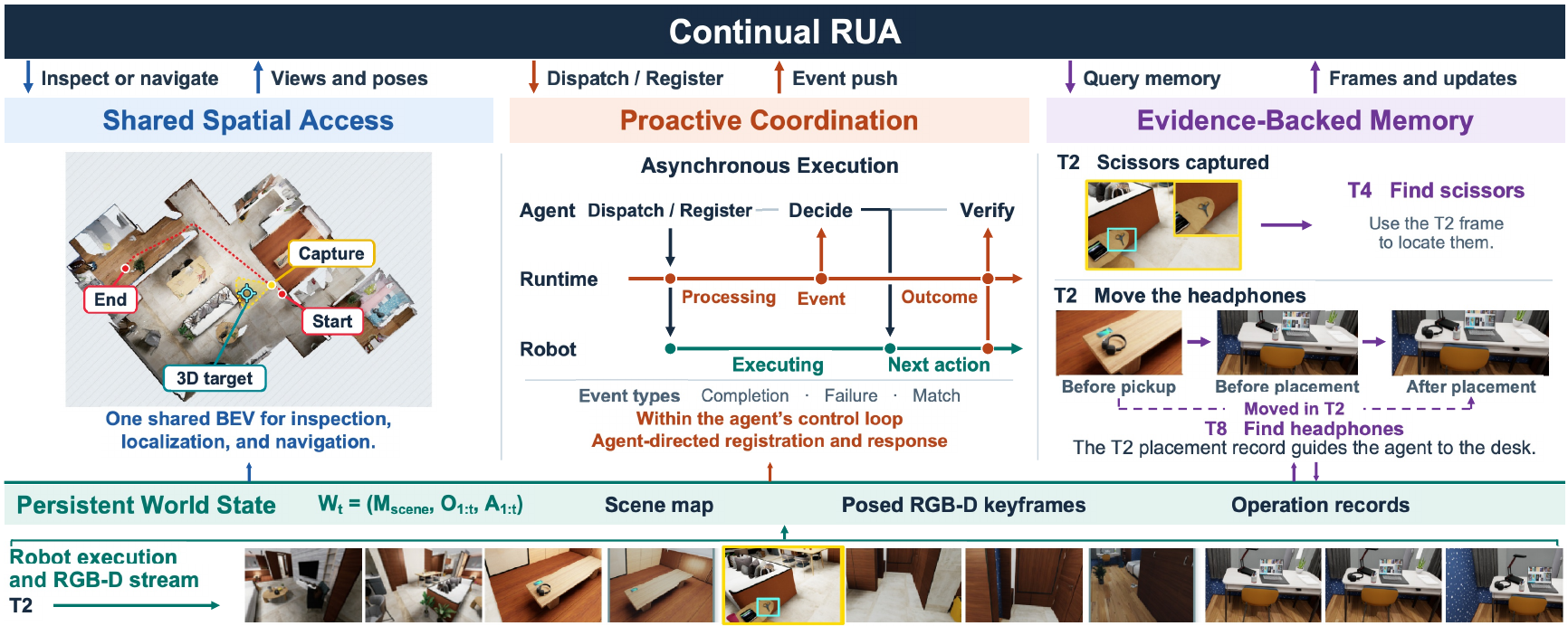}
\caption{\textbf{Persistent agent--robot runtime.} A common map supports \textbf{shared spatial access}. The agent directs event registration and response through \textbf{proactive coordination}. \textbf{Evidence-backed memory} links observations to manipulation records for reuse across tasks.}
\label{fig:framework}
\end{figure}

Continual RUA maintains sustained agent--robot interaction through three complementary mechanisms (Fig.~\ref{fig:framework}). \textbf{Shared spatial access} provides a unified spatial reference for grounding robot actions and retrieving prior observations. \textbf{Proactive coordination} allows the agent to dispatch asynchronous actions and register memory searches, while the runtime independently executes them and proactively delivers relevant events. \textbf{Evidence-backed memory} preserves selected visual observations and manipulation records, enabling the agent to retrieve past experience and account for action-induced changes in the environment.

Together, these mechanisms connect agent reasoning, ongoing robot execution, and accumulated physical experience through a persistent world state that spans reasoning turns, tasks, and agent sessions.

\subsection{Problem Formulation and Persistent World State}
\label{sec:formulation}

In an initially unknown environment, the agent receives instructions $g_1,\dots,g_K$ online. It sees $g_{k+1}$ only after $g_k$ succeeds or fails. The physical state carries over as $s^{(k+1)}_0 = s^{(k)}_{T_k}$. The robot maintains a \emph{persistent world state}
\begin{equation}
\mathcal{W}_t = (\mathcal{M}_{\mathrm{scene}},\, \mathcal{O}_{1:t},\, \mathcal{A}_{1:t}),
\label{eq:world_state}
\end{equation}
where $\mathcal{M}_{\mathrm{scene}}$ is the layout derived from online reconstruction, $\mathcal{O}_{1:t}$ the posed RGB-D history, and $\mathcal{A}_{1:t}$ the manipulation log. A \emph{fresh session} clears the agent's \emph{cross-task context} (conversation and workspace files) while preserving $s_t$ and $\mathcal{W}_t$.

\subsection{Shared Spatial Access}
\label{sec:spatial}

\noindent\textbf{Interactive Spatial Grounding.} The runtime maintains an online bird's-eye view (BEV) of $\mathcal{M}_{\mathrm{scene}}$ from RGB-D observations. The BEV displays unobserved regions, their boundaries with observed space, and the robot's current pose and past trajectory. The agent can select navigation goals directly on the BEV, including locations outside its current field of view.

\noindent\textbf{Memory-Guided Spatial Inspection.} The BEV further provides spatial access to accumulated visual experience. Selecting a region reveals nearby capture poses and their corresponding RGB observations without requiring an object name. For targets localized from memory (\S\ref{sec:memory}), the BEV displays candidate positions alongside their corresponding source viewpoints.

\subsection{Proactive Coordination}
\label{sec:events}

\noindent\textbf{Asynchronous Execution.} Our runtime decouples robot execution and memory retrieval from the agent's turn-based reasoning cycle. Robot actions dispatched and memory searches registered by the agent proceed asynchronously, independent of subsequent reasoning turns. Throughout execution, the runtime continuously acquires visual observations, selectively records motion keyframes, and logs manipulation outcomes. Action completions, failures, and search matches are proactively delivered to the agent upon availability, eliminating the need for repeated polling while preserving on-demand status queries.

\noindent\textbf{Agent-Directed Event Handling.} Whereas external monitors can interrupt execution from outside the agent's control loop~\citep{cen2026roc}, Continual RUA allows the agent to decide which activities to initiate, which events to monitor, and how to respond. For example, the agent can register a search during exploration and decide whether to pause navigation, inspect the retrieved observation, or continue exploring when a match arrives. Optional event interpretations link to the exact source frame IDs.

\subsection{Evidence-Backed Memory}
\label{sec:memory}

\noindent\textbf{Observation Acquisition and Retrieval.} During motion, the runtime stores a timestamped, posed RGB-D frame in $\mathcal{O}$ when mean Lucas--Kanade optical flow over Shi--Tomasi features exceeds 50 pixels~\citep{maggio2025vggt-slam}. Normalized PE-Core embeddings~\citep{bolya2025PerceptionEncoder} index each image and 15 overlapping crops. Text queries rank frames by maximum text--image similarity across these embeddings, deferring near-duplicate viewpoints. For manipulated objects, retrieval also prioritizes frames from recent successful operations. Each result includes image references, metadata, and any linked operations.

\noindent\textbf{Manipulation-Aware Updates.} Successful picks and placements bypass keyframe filtering. Each record in $\mathcal{A}$ links the object, task, action type, and timestamp to aligned pre/post-action RGB-D frames. Picks suppress stale source geometry and transport duplicates. Placements integrate observed destination geometry, including jointly moved objects.

When retrieving observation $o$, the runtime projects the volume $\mathcal{V}_a$ modified by a later operation $a$ ($t_o<t_a$) into the view at $T_o$ and checks depth against $D_o$. Unoccluded overlap yields a \emph{corroborated} link to the operation's pre/post-action evidence. Boundary or occluded overlap yields a \emph{possible} link. Both preserve the original observation.

\noindent\textbf{On-Demand 3D Localization.} The agent allocates up to 20 retrieved frames for text-conditioned SAM3 segmentation~\citep{carion2025sam3segmentconcepts}, sharing encodings across batched queries. Backprojecting masked depth yields world-frame point clouds for fitting oriented 3D boxes. For the same canonical query, a detection matches the nearest instance if their center distance is at most
\begin{equation}
d_{\max}(i,j) = \max\!\left(0.10\,\mathrm{m},\; 0.15\min(\|\mathbf{e}_i\|_2, \|\mathbf{e}_j\|_2)\right),
\label{eq:assoc}
\end{equation}
where $\mathbf{e}$ denotes box extent, or if either center lies inside the other box padded by $0.05\,\mathrm{m}$. Depth, confidence, and multi-view checks filter candidates for BEV navigation (\S\ref{sec:spatial}). On arrival, the agent verifies the target with fresh RGB-D observations before picking or placing.

\section{Experiments}
\label{sec:experiments}
\begin{figure}[htbp]
\centering
\includegraphics[width=0.8\textwidth]{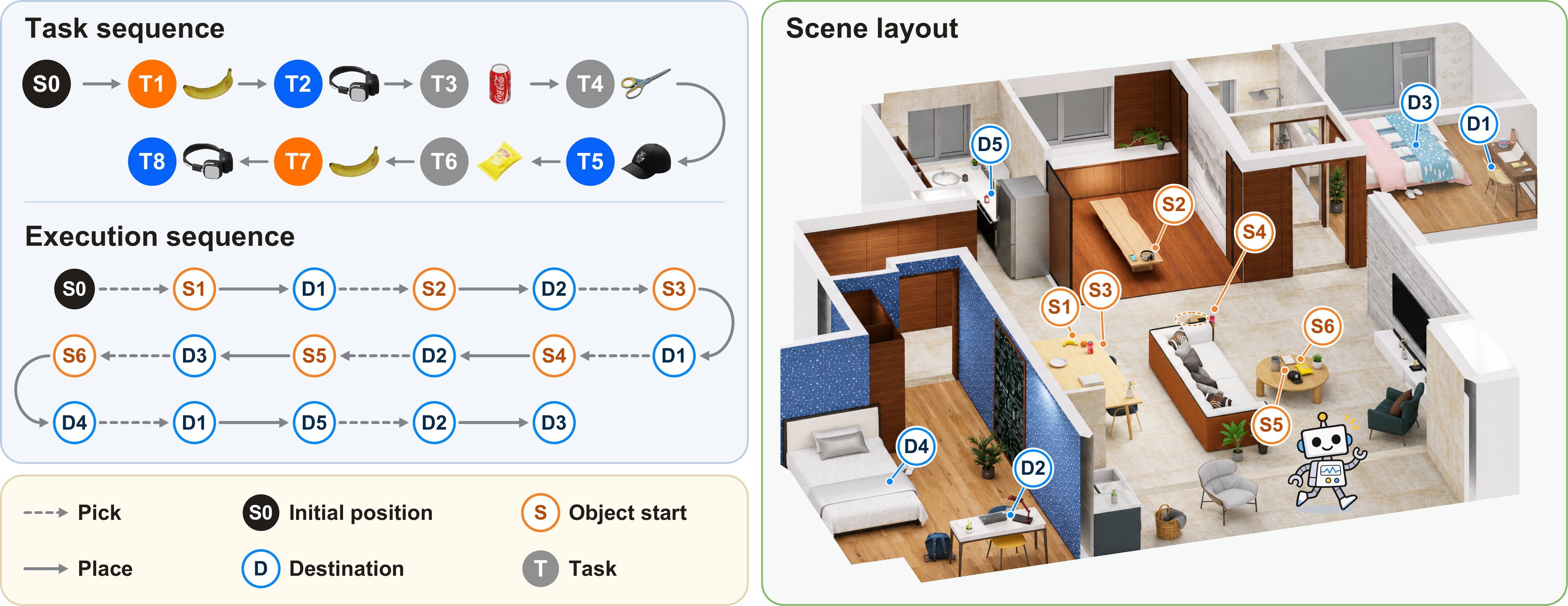}
\caption{\textbf{An example of the sequential object rearrangement tasks.} Left: the eight-task sequence and corresponding pick-and-place execution sequence. Right: the residential scene layout with initial object locations (S1--S6) and destinations (D1--D5). Tasks are executed without environment resets, requiring the agent to track object relocations across tasks.}
\label{fig:bench}
\end{figure}

We evaluate our approach on sequential mobile manipulation tasks in evolving household environments (Fig.~\ref{fig:bench}). Our experiments address three questions: (i) whether the proposed interaction and memory mechanisms improve task completion and execution efficiency over conventional tool-based agents and existing memory backends; (ii) how interaction continuity and persistent experience reuse contribute to these improvements; and (iii) whether persistent experience can be reused across task and session boundaries, particularly when earlier actions change the environment. We further evaluate transfer to the HabitatGS lifelong navigation benchmark~\citep{xia2026habitat}.

\subsection{Experimental Setup}
\label{sec:setup}
\paragraph{Task Suite}
Built in NVIDIA Isaac Sim~\citep{gao2026nvidiaisaacsimenabling}, the task suite uses three furnished residential scenes adapted from GRUtopia~\citep{grutopia} and populated with objects drawn from publicly available asset collections~\citep{calli2017yale,hao2025mesatask,yin2026geniesim30}. Each scene features eight sequential rearrangement tasks designed to evaluate the agent's ability to \emph{reuse previously seen observations}, \emph{retrieve incidental observations}, and \emph{track object relocations across tasks}. Instructions are issued sequentially, and the environment is not reset between tasks. Later tasks may involve objects or destinations previously observed by the agent through tool outputs or captured incidentally during motion without being presented to the agent at the time. They may also require locating objects relocated by the agent's own actions.

\paragraph{Evaluation metrics}
We evaluate task completion rate (CR), traveled distance (TD), the number of model responses (MR), and total token consumption (TC). CR is the fraction of successfully completed tasks in a sequence. TD measures the total distance traveled by the robot, while MR and TC characterize agent interaction and model usage, respectively. TC includes cached and uncached input, output, and reasoning tokens. 

\paragraph{Baselines}
We compare our approach with three baselines:
\textbf{Vanilla}, a conventional tool-based agent with independent tools, 2D navigation goals, live-view manipulation, and status polling, without external memory; and two existing spatial memory methods, \textbf{3D-Mem}~\citep{yang2025_3dmem} and \textbf{DovSG}~\citep{yan2025dovsg}, which employ visual snapshots and dynamic scene graphs, respectively.
We consider two evaluation settings. In the \emph{continuous-session setting}, Vanilla and our full system (\textbf{Ours}) retain their agent sessions across tasks. To isolate the contribution of external memory from the model's retained cross-task context, we evaluate all memory backends under a \emph{fresh-session setting}. In this setting, the agent session and workspace are reset between tasks, while the physical state $s_t$ and persistent world representation $\mathcal{W}_t$ carry over. We compare our system (\textbf{Ours-Fresh}) with adapted implementations of 3D-Mem and DovSG, integrating their respective memory components into our framework under a common evaluation protocol. 

\paragraph{Implementation details}
All mobile manipulation configurations use GPT-6 Astra with medium reasoning effort and share identical initial scene states. Context compaction is triggered whenever the agent context reaches 64K tokens, including in fresh-session settings, and at task boundaries in continuous sessions.
Agents select navigation goals exclusively within explored
regions of the online RGB-D map, with navigation executed through collision-checked tracking of A* waypoints. Local motion commands, such as \texttt{move}, remain available for incremental exploration and fine-grained positioning.
Similar to MORE~\citep{mohammadi2025more}, we employ magic pick-and-place actions with a manipulation range of $1.5\,\mathrm{m}$. Each configuration is evaluated over five eight-task runs per scene (40 task attempts per scene, 120 per configuration), with a per-task timeout of $3{,}600\,\mathrm{s}$ and no physical resets between tasks. For each configuration, we report the mean and standard deviation across 15 eight-task runs. TD, MR, and TC are accumulated over each run.

\subsection{Comparison with Baselines}
\label{sec:exp_baselines}

\begin{table}[t]
\centering
\caption{Overall sequential mobile manipulation performance.}
\label{tab:main_results}
\small
\setlength{\tabcolsep}{5pt}
\renewcommand{\arraystretch}{0.95}
\begin{tabular}{lrrrr}
\toprule
Method
& CR (\%) $\uparrow$
& TD (m) $\downarrow$
& MR $\downarrow$
& TC (M) $\downarrow$ \\
\midrule
\multicolumn{5}{l}{\emph{Continuous session}} \\

Vanilla
& 91.7\textpm{}11.3
& 192.17\textpm{}47.73
& 360.1\textpm{}61.7
& 21.101\textpm{}8.792 \\

\textbf{Ours}
& \textbf{99.2}\textpm{}3.2
& \textbf{139.29}\textpm{}12.83
& \textbf{135.7}\textpm{}16.6
& \textbf{4.668}\textpm{}0.816 \\

\midrule
\multicolumn{5}{l}{\emph{Fresh session}} \\

Ours w/ 3D-Mem
& 85.0\textpm{}9.7
& 237.54\textpm{}85.66
& 254.2\textpm{}52.5
& 8.317\textpm{}2.041 \\

Ours w/ DovSG
& 87.5\textpm{}14.2
& 239.02\textpm{}63.67
& 199.1\textpm{}37.6
& 7.303\textpm{}1.715 \\

\textbf{Ours-Fresh}
& \textbf{95.0}\textpm{}6.3
& \textbf{177.40}\textpm{}50.58
& \textbf{159.3}\textpm{}45.3
& \textbf{5.319}\textpm{}2.015 \\
\bottomrule
\end{tabular}
\end{table}

\paragraph{Comparison with conventional tool-based agents}
Table~\ref{tab:main_results} summarizes the performance of our approach under the two session settings. Compared with Vanilla, our full system increases average task completion from $91.7\%$ to $99.2\%$ while reducing traveled distance by $27.5\%$, model responses by $62.3\%$, and token consumption by $77.9\%$. These results demonstrate that sustained agent--robot interaction improves task completion while substantially reducing both physical execution costs and agent-side overhead.

\paragraph{Comparison with existing spatial memory methods}
Under the fresh-session setting, Ours-Fresh achieves the best mean performance across all four metrics among the evaluated memory backends. It attains a completion rate of $95.0\%$, compared with $85.0\%$ for 3D-Mem and $87.5\%$ for DovSG. One possible explanation is that linking historical observations to manipulation records helps the agent identify potentially stale evidence when revisiting regions it has modified. Ours-Fresh also reduces traveled distance by $25.3\%$ and $25.8\%$, model responses by $37.3\%$ and $20.0\%$, and token consumption by $36.1\%$ and $27.2\%$, respectively. The results indicate that our persistent memory supports efficient experience reuse even when earlier task conversations and workspace contents are unavailable.

\subsection{Ablation Study}
\label{sec:exp_ablation}

To examine the contributions of the proposed interaction and memory mechanisms, we evaluate the following ablated configurations in addition to \textbf{Vanilla} and \textbf{Ours}:
    \textbf{Ours-NM}: removes evidence-backed memory while retaining shared spatial access and proactive coordination.
    \textbf{Ours-Poll}: replaces proactive delivery of action outcomes and search matches and associated prompts with status polling while retaining shared spatial access and background memory capture.
Table~\ref{tab:sequence_costs} reports the results averaged across the three scenes.

\begin{table}[t]
\centering
\caption{Overall ablation results.
Sp., Ev., and Mem. denote shared spatial access, proactive event
delivery, and evidence-backed memory, respectively.}
\label{tab:sequence_costs}
\small
\setlength{\tabcolsep}{3pt}
\renewcommand{\arraystretch}{1.05}
\begin{tabular*}{0.95\linewidth}{@{\extracolsep{\fill}}lcccrrrr@{}}
\toprule
Method & Sp. & Ev. & Mem.
& CR (\%) $\uparrow$
& TD (m) $\downarrow$
& MR $\downarrow$
& TC (M) $\downarrow$ \\
\midrule
Vanilla
& -- & -- & --
& 91.7\textpm{}11.3
& 192.17\textpm{}47.73
& 360.1\textpm{}61.7
& 21.101\textpm{}8.792 \\

Ours-NM
& \checkmark & \checkmark & --
& 91.7\textpm{}10.2
& 218.46\textpm{}60.88
& 149.1\textpm{}28.2
& 5.185\textpm{}1.315 \\

Ours-Poll
& \checkmark & -- & \checkmark
& 96.7\textpm{}5.7
& 172.11\textpm{}33.09
& 256.7\textpm{}75.2
& 10.096\textpm{}4.625 \\

\textbf{Ours}
& \checkmark & \checkmark & \checkmark
& \textbf{99.2}\textpm{}3.2
& \textbf{139.29}\textpm{}12.83
& \textbf{135.7}\textpm{}16.6
& \textbf{4.668}\textpm{}0.816 \\
\bottomrule
\end{tabular*}
\end{table}
\paragraph{Effect of interaction continuity}
Comparing Ours-NM with Vanilla evaluates the joint contribution of shared spatial access and proactive event delivery without external memory. Both achieve an average completion rate of $91.7\%$, while Ours-NM reduces model responses by $58.6\%$ and token consumption by $75.4\%$. Yet Ours-NM travels $13.7\%$ farther than Vanilla ($218.46$ vs.\ $192.17$ m). In this comparison, fewer interactions with the model do not translate into shorter robot paths.
Ours-Poll retains shared spatial access and evidence-backed memory but uses status polling and corresponding prompts. Relative to Ours-Poll, Ours reduces model responses by $47.2\%$, token consumption by $53.8\%$, and traveled distance by $19.1\%$ overall. With memory enabled, proactive feedback reduces the need for repeated status queries during execution.

\paragraph{Effect of persistent experience reuse}
Adding evidence-backed memory to Ours-NM increases average completion from $91.7\%$ to $99.2\%$ and reduces traveled distance by $36.2\%$ ($218.46$ to $139.29$ m), while also reducing model responses and token consumption by $9.0\%$ and $10.0\%$, respectively. These results suggest that reusing prior observations and manipulation records helps the robot avoid redundant travel across tasks.

\paragraph{Cross-session continuity}
With the same evidence-backed memory, Ours-Fresh completes $95.0\%$ of tasks after the conversation and workspace are reset between tasks (Table~\ref{tab:main_results}). Retaining cross-task agent context further improves completion by $4.2$ percentage points while reducing traveled distance by $21.5\%$, model responses by $14.9\%$, and token consumption by $12.2\%$.

\subsection{Transfer to Lifelong Navigation}
\label{sec:exp_generalization}

To evaluate applicability beyond mobile manipulation, we integrate our evidence-backed memory with SuperNav's Geo executor~\citep{zhang2026supernav} and evaluate lifelong navigation on the multi-goal setting of HabitatGS~\citep{xia2026habitat}, comprising 150 episodes across 58 scenes. Following SuperNav~\citep{zhang2026supernav}, we use a geodesic distance threshold of $1\,\mathrm{m}$ to approved target viewpoints and require an explicit \texttt{STOP} for overall task success.

As shown in Table~\ref{tab:supernav-habitatgs-results}, our approach improves both success rate (SR) and success weighted by path length (SPL). Using the same reasoning backbone as SuperNav Geo, GPT-5.6 Terra (High), our approach improves SR from $34.00\%$ to $47.33\%$ and SPL from $0.1388$ to $0.1891$. With GPT-6.1 Sol (Medium), the system achieves $83.33\%$ SR and $0.4772$ SPL. 
To assess performance across successive goals, we report stage-wise success rates ($\mathrm{SR}_k$), defined as the fraction of episodes completing the first $k$ goals in order among those containing at least $k$ goals, without requiring explicit stopping. With GPT-5.6 Terra (High), our approach outperforms SuperNav Geo from the second stage onward. Among the 38 episodes with at least five goals, $\mathrm{SR}_5$ increases from $39.47\%$ to $57.89\%$ with the same backbone. With GPT-6.1 Sol, stage-wise success rates exceed $86\%$ across all five stages. These results provide initial evidence that persistent experience reuse can transfer from mobile manipulation to lifelong navigation.

\begin{table}[t]
    \centering
    \small
    \setlength{\tabcolsep}{4pt}
    \renewcommand{\arraystretch}{1.05}
    \caption{Multi-object navigation performance on HabitatGS.}
    \label{tab:supernav-habitatgs-results}
    \begin{tabular}{lrrrrrrr}
        \toprule
        Method
        & SR (\%) $\uparrow$
        & SPL $\uparrow$
        & $\mathrm{SR}_1 \uparrow$
        & $\mathrm{SR}_2 \uparrow$
        & $\mathrm{SR}_3 \uparrow$
        & $\mathrm{SR}_4 \uparrow$
        & $\mathrm{SR}_5 \uparrow$ \\
        \midrule
        Eligible episodes
        & 150 & 150
        & 150 & 150 & 112 & 75 & 38 \\
        \midrule
        SuperNav Geo
        & 34.00 & 0.1388
        & 85.33 & 62.00 & 48.21 & 38.67 & 39.47 \\
        Ours + GPT-5.6 Terra
        & 47.33 & 0.1891
        & 84.00 & 64.67 & 60.71 & 57.33 & 57.89 \\
        Ours + GPT-6.1 Sol
        & \textbf{83.33} & \textbf{0.4772}
        & \textbf{94.00} & \textbf{87.33}
        & \textbf{86.61} & \textbf{88.00}
        & \textbf{86.84} \\
        \bottomrule
    \end{tabular}
\end{table}

\section{Limitations and Future Work}

Our mobile manipulation experiments use simulated household environments with idealized magic pick-and-place actions, which do not capture the uncertainties of physical grasping and motion planning. The evaluation covers three scenes with eight sequential tasks each and a single reasoning backbone for manipulation. We have yet to characterize end-to-end latency. Our memory updates primarily track changes induced by the robot's own manipulations. Unobserved changes caused by people or other agents may leave retrieved observations out of date.
Future work will evaluate the system on physical robots, profile latency across motion, memory localization, and agent reasoning, and test additional reasoning backbones across more diverse scenes and tasks. Longer deployments will also allow us to measure how storage and retrieval costs grow as observations accumulate.

\section{Conclusion}

We introduce Continual RUA, a paradigm that extends physical interaction and experience accumulation beyond individual reasoning turns and agent sessions. Our persistent agent--robot runtime realizes this paradigm through shared spatial access, proactive coordination, and evidence-backed memory.
Experiments reveal complementary roles for interaction continuity and persistent experience reuse. Shared spatial access and proactive coordination reduce agent-side overhead. Reusing observations and manipulation records improves task completion and reduces physical travel. The agent can still draw on this evidence after a session reset. Results on lifelong navigation provide initial evidence that the memory mechanism transfers beyond mobile manipulation.

\clearpage
\bibliographystyle{plainnat}
\bibliography{arxiv_v1_refs}

@string{CVPR = "CVPR"}

@string{ICRA = "ICRA"}

@string{IROS = "IROS"}

@string{RSS = "RSS"}

@string{CoRL = "CoRL"}

@string{ICML = "ICML"}

@string{ICLR = "ICLR"}

@string{NeurIPS = "NeurIPS"}

@string{RA-L = "IEEE RA-L"}

@string{IEEEAccess = "IEEE Access"}

@string{IJRR = "IJRR"}

@string{ACL = "ACL"}

@string{EMNLP = "EMNLP"}

@inproceedings{ahn2022saycan,
  author = {Ichter, Brian and others},
  title = {\href{https://proceedings.mlr.press/v205/ichter23a.html}{Do As {I} Can, Not As {I} Say: Grounding Language in Robotic Affordances}},
  booktitle = CoRL,
  year = {2023}
}

@inproceedings{banwasi2026messymem,
  author = {Banwasi, Anuva and others},
  title = {\href{https://arxiv.org/abs/2609.15976}{{MessyMem}: Learning-from-Doing Memory for Mobile Manipulation}},
  booktitle = CoRL,
  year = {2026}
}

@inproceedings{bolya2025PerceptionEncoder,
  author = {Bolya, Daniel and others},
  title = {\href{https://proceedings.neurips.cc/paper_files/paper/2025/hash/57bc0a850255e2041341bf74c7e2b9fa-Abstract-Conference.html}{{Perception Encoder}: The Best Visual Embeddings Are Not at the Output of the Network}},
  booktitle = NeurIPS,
  year = {2025}
}

@inproceedings{carion2025sam3segmentconcepts,
  author = {Carion, Nicolas and others},
  title = {\href{https://proceedings.iclr.cc/paper_files/paper/2026/hash/e0982cbc81401df3430ee1ff780dc7a2-Abstract-Conference.html}{{SAM 3}: Segment Anything with Concepts}},
  booktitle = ICLR,
  year = {2026}
}

@misc{cen2026roc,
  author = {Cen, Zilang and others},
  title = {\href{https://arxiv.org/abs/2611.26341}{Reasoning on Call: Efficient Agentic Robot Control for Long-Horizon Robot Manipulation}},
  howpublished = {arXiv:2611.26341},
  year = {2026}
}

@inproceedings{chang2023goat,
  author = {Chang, Matthew and others},
  title = {\href{https://roboticsproceedings.org/rss20/p073.html}{{GOAT}: {GO} to Any Thing}},
  booktitle = RSS,
  year = {2024}
}

@inproceedings{fu2026capx,
  author = {Fu, Letian and others},
  title = {\href{https://proceedings.mlr.press/v306/fu26u.html}{{CaP-X}: A Framework for Benchmarking and Improving Coding Agents for Robot Manipulation}},
  booktitle = ICML,
  year = {2026}
}

@misc{gao2026nvidiaisaacsimenabling,
  author = {Gao, Sicong and others},
  title = {\href{https://arxiv.org/abs/2606.03551}{{NVIDIA Isaac Sim}: Enabling Scalable, {GPU}-Accelerated Simulation for Robotics}},
  howpublished = {arXiv:2606.03551},
  year = {2026}
}

@inproceedings{gu2024conceptgraphs,
  author = {Gu, Qiao and others},
  title = {\href{https://concept-graphs.github.io/}{{ConceptGraphs}: Open-Vocabulary {3D} Scene Graphs for Perception and Planning}},
  booktitle = ICRA,
  year = {2024}
}

@misc{grutopia,
  author = {Wang, Hanqing and others},
  title = {\href{https://arxiv.org/abs/2407.10943}{{GRUtopia}: Dream General Robots in a City at Scale}},
  howpublished = {arXiv:2407.10943},
  year = {2024}
}

@inproceedings{hu2026astranavmemory,
  author = {Hu, Junjun and others},
  title = {\href{https://openaccess.thecvf.com/content/CVPR2026/html/Hu_AstraNav-Memory_Contexts_Compression_for_Long_Memory_CVPR_2026_paper.html}{{AstraNav-Memory}: Contexts Compression for Long Memory}},
  booktitle = CVPR,
  year = {2026}
}

@misc{hu2026via,
  author = {Hu, Hengyuan and others},
  title = {\href{https://arxiv.org/abs/2607.11119}{{VIA}: Visual Interface Agent for Robot Control}},
  howpublished = {arXiv:2607.11119},
  year = {2026}
}

@inproceedings{huang2023innermonologue,
  author = {Huang, Wenlong and others},
  title = {\href{https://proceedings.mlr.press/v205/huang23c.html}{Inner Monologue: Embodied Reasoning through Planning with Language Models}},
  booktitle = CoRL,
  year = {2023}
}

@inproceedings{huang2023vlmaps,
  author = {Huang, Chenguang and others},
  title = {\href{https://vlmaps.github.io/}{Visual Language Maps for Robot Navigation}},
  booktitle = ICRA,
  year = {2023}
}

@misc{huh2026homebody,
  author = {Huh, Gio and others},
  title = {\href{https://tml.stanford.edu/homebody/}{{HomeBody}: A Humanoid That Explores, Remembers, and Acts on Its Own}},
  howpublished = {Project report},
  year = {2026}
}

@article{jiang2025dualmap,
  author = {Jiang, Jiajun and others},
  title = {\href{https://arxiv.org/abs/2506.01950}{{DualMap}: Online Open-Vocabulary Semantic Mapping for Natural Language Navigation in Dynamic Changing Scenes}},
  journal = RA-L,
  volume = {10},
  number = {12},
  pages = {12612--12619},
  year = {2025}
}

@inproceedings{ju2026momagraph,
  author = {Ju, Yuanchen and others},
  title = {\href{https://proceedings.iclr.cc/paper_files/paper/2026/hash/9baf31febefde7bd76023c2d2f13cbd7-Abstract-Conference.html}{{MomaGraph}: State-Aware Unified Scene Graphs with Vision-Language Models for Embodied Task Planning}},
  booktitle = ICLR,
  year = {2026}
}

@inproceedings{khanna2024goatbench,
  author = {Khanna, Mukul and others},
  title = {\href{https://openaccess.thecvf.com/content/CVPR2024/html/Khanna_GOAT-Bench_A_Benchmark_for_Multi-Modal_Lifelong_Navigation_CVPR_2024_paper.html}{{GOAT-Bench}: A Benchmark for Multi-Modal Lifelong Navigation}},
  booktitle = CVPR,
  year = {2024}
}

@misc{lai2026towardagentic,
  author = {Lai, Yuxiang and others},
  title = {\href{https://arxiv.org/abs/2611.34778}{Toward Agentic Robotics: A Large-Scale Study of Harness Design for Robot-Use Agents}},
  howpublished = {arXiv:2611.34778},
  year = {2026}
}

@inproceedings{lee2026ltmem,
  author = {Lee, Yumin and others},
  title = {\href{https://arxiv.org/abs/2608.19059}{{LT-Mem}: Volatility-Aware Spatio-Temporal Memory for Lifelong Scene Understanding}},
  booktitle = IROS,
  year = {2026}
}

@inproceedings{lei2025robomemory,
  author = {Lei, Mingcong and others},
  title = {\href{https://sp4595.github.io/robomemory/}{{RoboMemory}: A Brain-Inspired Multi-Memory Agentic Framework for Interactive Environmental Learning in Physical Embodied Systems}},
  booktitle = CoRL,
  year = {2026}
}

@inproceedings{liang2022codeaspolicies,
  author = {Liang, Jacky and others},
  title = {\href{https://ieeexplore.ieee.org/document/10160591}{Code as Policies: Language Model Programs for Embodied Control}},
  booktitle = ICRA,
  year = {2023}
}

@misc{liu2026proactiverobot,
  author = {Liu, Fengkai and others},
  title = {\href{https://arxiv.org/abs/2610.08344}{Proactive Robot Assistance via Event-Driven Reasoning over State Changes}},
  howpublished = {arXiv:2610.08344},
  year = {2026}
}

@inproceedings{maggio2025vggt-slam,
  author = {Maggio, Dominic and others},
  title = {\href{https://proceedings.neurips.cc/paper_files/paper/2025/hash/bc65ab11abfbad890171109686233f4e-Abstract-Conference.html}{{VGGT-SLAM}: Dense {RGB} {SLAM} Optimized on the {SL(4)} Manifold}},
  booktitle = NeurIPS,
  year = {2025}
}

@inproceedings{mohammadi2025more,
  author = {Mohammadi, Mohammad and others},
  title = {\href{https://ieeexplore.ieee.org/document/11247596}{{MORE}: Mobile Manipulation Rearrangement Through Grounded Language Reasoning}},
  booktitle = IROS,
  year = {2025}
}

@misc{shi2026navharness,
  author = {Shi, Haoxiang and others},
  title = {\href{https://arxiv.org/abs/2609.39915}{{NavHarness}: Adaptive Goals for Agentic Vision-Language Navigation}},
  howpublished = {arXiv:2609.39915},
  year = {2026}
}

@misc{tian2026abot,
  author = {Tian, Jiayi and others},
  title = {\href{https://arxiv.org/abs/2607.10350}{{ABot-AgentOS}: A General Robotic Agent {OS} with Lifelong Multi-Modal Memory}},
  howpublished = {arXiv:2607.10350},
  year = {2026}
}

@article{vemprala2024chatgptrobotics,
  author = {Vemprala, Sai H. and others},
  title = {\href{https://doi.org/10.1109/ACCESS.2024.3387941}{{ChatGPT} for Robotics: Design Principles and Model Abilities}},
  journal = IEEEAccess,
  volume = {12},
  pages = {55682--55696},
  year = {2024}
}

@article{yan2025dovsg,
  author = {Yan, Zhijie and others},
  title = {\href{https://doi.org/10.1109/LRA.2025.3547643}{Dynamic Open-Vocabulary {3D} Scene Graphs for Long-Term Language-Guided Mobile Manipulation}},
  journal = RA-L,
  volume = {10},
  number = {5},
  pages = {4252--4259},
  year = {2025}
}

@inproceedings{yang2025_3dmem,
  author = {Yang, Yuncong and others},
  title = {\href{https://arxiv.org/abs/2411.17735}{{3D-Mem}: {3D} Scene Memory for Embodied Exploration and Reasoning}},
  booktitle = CVPR,
  year = {2025}
}

@misc{yuan2026unirobotagent,
  author = {Yuan, Jiarui and others},
  title = {\href{https://arxiv.org/abs/2611.01560}{Democratizing Robot-Use Agents: A Unified Harness with Open Models}},
  howpublished = {arXiv:2611.01560},
  year = {2026}
}

@misc{zhang2026supernav,
  author = {Zhang, Jinkai and others},
  title = {\href{https://arxiv.org/abs/2610.12126}{{SuperNav}: An Agentic Navigation System for Any Task in Any Scene}},
  howpublished = {arXiv:2610.12126},
  year = {2026}
}

@misc{zhou2026navgpt3,
  author = {Zhou, Gengze and others},
  title = {\href{https://arxiv.org/abs/2610.10787}{{NavGPT-3}: Harnessing Context in a Hierarchical Navigation Runtime}},
  howpublished = {arXiv:2610.10787},
  year = {2026}
}

@inproceedings{hao2025mesatask,
  author = {Hao, Jinkun and others},
  title = {\href{https://doi.org/10.52202/085713-4068}{{MesaTask}: Towards Task-Driven Tabletop Scene Generation via {3D} Spatial Reasoning}},
  booktitle = NeurIPS,
  year = {2025}
}

@misc{yin2026geniesim30,
  author = {Yin, Chenghao and others},
  title = {\href{https://arxiv.org/abs/2601.02078}{{Genie Sim 3.0}: A High-Fidelity Comprehensive Simulation Platform for Humanoid Robot}},
  howpublished = {arXiv:2601.02078},
  year = {2026}
}

@article{calli2017yale,
  author = {Calli, Berk and others},
  title = {\href{https://doi.org/10.1177/0278364917700714}{{Yale-CMU-Berkeley} dataset for robotic manipulation research}},
  journal = IJRR,
  volume = {36},
  number = {3},
  pages = {261--268},
  year = {2017}
}

@inproceedings{adubredu2021probabilistic,
  author = {Adu-Bredu, Alphonsus and others},
  title = {\href{https://arxiv.org/abs/2110.09153}{Probabilistic Inference in Planning for Partially Observable Long Horizon Problems}},
  booktitle = IROS,
  year = {2021}
}

@misc{anonymous2026openbeliefnav,
  author = {Nguyen, Dinh Tuan and others},
  title = {\href{https://openbelief-nav.github.io/}{{OpenBelief-Nav}: Evidence-Preserving Object Memory for Open-Vocabulary Language-Guided Navigation}},
  howpublished = {Project report},
  year = {2026}
}

@misc{chang2026jitoma,
  author = {Chang, Yue and others},
  title = {\href{https://arxiv.org/abs/2607.13245}{Just-In-Time Scene Graph Growth: Combating Perceptual Saturation in Long-Horizon Robotics}},
  howpublished = {arXiv:2607.13245},
  year = {2026}
}

@misc{chen2026eta,
  author = {Chen, Yitong and others},
  title = {\href{https://arxiv.org/abs/2608.03924}{{ETA}: A New Agentic Paradigm for Embodied Tasks}},
  howpublished = {arXiv:2608.03924},
  year = {2026}
}

@misc{gorlo2026worth,
  author = {Gorlo, Nicolas and others},
  title = {\href{https://arxiv.org/abs/2606.03787}{Worth Remembering: Surprise-Gated Robot Episodic Memory}},
  howpublished = {arXiv:2606.03787},
  year = {2026}
}

@inproceedings{guo2026tmem,
  author = {Guo, Weidong and others},
  title = {\href{https://aclanthology.org/2026.emnlp-main.427/}{{T-Mem}: Memory That Anticipates, Not Archives}},
  booktitle = EMNLP,
  year = {2026}
}

@misc{lei2026navmcp,
  author = {Lei, Zixing and others},
  title = {\href{https://arxiv.org/abs/2608.30396}{Scaffolding Foundation Models into Physical-World Agents Pushes the Frontier of Long-Horizon Navigation}},
  howpublished = {arXiv:2608.30396},
  year = {2026}
}

@misc{li2026lifelongcrossnav,
  author = {Li, Zehui and others},
  title = {\href{https://arxiv.org/abs/2608.07079}{{LifelongCrossNav}: Persistent {3D} Semantic Memory for Cross-Floor Multi-Object Navigation}},
  howpublished = {arXiv:2608.07079},
  year = {2026}
}

@article{maggio2026foundit,
  author = {Maggio, Dominic and others},
  title = {\href{https://doi.org/10.1109/LRA.2026.3746105}{{FOUND-IT}: Foundation-Model-First Task-Driven {3D} Scene Graphs with Granularity on Demand}},
  journal = RA-L,
  volume = {11},
  number = {12},
  pages = {14140--14147},
  year = {2026}
}

@inproceedings{pei2026oval,
  author = {Pei, Jiahua and others},
  title = {\href{https://doi.org/10.1109/SMC63593.2026.11789293}{{OVAL}: Open-Vocabulary Augmented Memory Model for Lifelong Object Goal Navigation}},
  booktitle = {IEEE SMC},
  pages = {727--734},
  year = {2026}
}

@misc{sheng2026navjev,
  author = {Sheng, Kai and others},
  title = {\href{https://arxiv.org/abs/2609.34969}{{NavJev}: Efficient Vision-Language Navigation via Action-Centric Visual Compression and Discriminative Action-Semantic Memory}},
  howpublished = {arXiv:2609.34969},
  year = {2026}
}

@misc{wei2026memoryvln,
  author = {Wei, Xueyao and others},
  title = {\href{https://arxiv.org/abs/2610.18478}{{MemoryVLN}: From Ego-Aware Memory Representation to Cross-Context Memory Reuse in Vision-Language Navigation}},
  howpublished = {arXiv:2610.18478},
  year = {2026}
}

@misc{xie2026naviagent,
  author = {Xie, Wenyuan and others},
  title = {\href{https://arxiv.org/abs/2609.20388}{{Navi-Agent}: Unlocalized Monocular Navigation Agent}},
  howpublished = {arXiv:2609.20388},
  year = {2026}
}

@inproceedings{yokoyama2024vlfm,
  author = {Yokoyama, Naoki and others},
  title = {\href{https://naoki.io/portfolio/vlfm}{{VLFM}: Vision-Language Frontier Maps for Zero-Shot Semantic Navigation}},
  booktitle = ICRA,
  year = {2024}
}

@inproceedings{yu2026memora,
  author = {Yu, Zihao and others},
  title = {\href{https://aclanthology.org/2026.findings-emnlp.1211/}{{MEMORA}: Embodied Action Memory from Egocentric Videos for Reasoning and Planning}},
  booktitle = {Findings of EMNLP},
  year = {2026}
}

@article{yuan2026star,
  author = {Yuan, Mingfeng and others},
  title = {\href{https://ieeexplore.ieee.org/document/11456661}{{STaR}: Scalable Task-Conditioned Retrieval for Long-Horizon Multi-Modal Robot Memory}},
  journal = RA-L,
  volume = {11},
  number = {5},
  pages = {5994--6001},
  year = {2026}
}

@misc{zeng2026kemo,
  author = {Zeng, Yihan and others},
  title = {\href{https://arxiv.org/abs/2606.23589}{{KEMO}: Event-Driven Keyframe Memory for Long-Horizon Robot Manipulation with {VLA} Policies}},
  howpublished = {arXiv:2606.23589},
  year = {2026}
}

@inproceedings{zhang2025mapnav,
  author = {Zhang, Lingfeng and others},
  title = {\href{https://aclanthology.org/2025.acl-long.638/}{{MapNav}: A Novel Memory Representation via Annotated Semantic Maps for {VLM}-Based Vision-and-Language Navigation}},
  booktitle = ACL,
  year = {2025}
}

@misc{zhou2026holoagent,
  author = {Zhou, Xiaolin and others},
  title = {\href{https://arxiv.org/abs/2606.23565}{{HoloAgent-0}: A Unified Embodied Agent Framework with {3D} Spatial Memory}},
  howpublished = {arXiv:2606.23565},
  year = {2026}
}

@misc{chen2026robocasamem,
  author = {Chen, Sihang and others},
  title = {\href{https://arxiv.org/abs/2611.06475}{{RoboCasa-Mem}: Benchmarking Environment and Process Memory in Long-Horizon Mobile Manipulation}},
  howpublished = {arXiv:2611.06475},
  year = {2026}
}

@misc{jia2026agentaspolicy,
  author = {Jia, Mengzhao and others},
  title = {\href{https://arxiv.org/abs/2609.12541}{Agent as Policy for Robotic Manipulation}},
  howpublished = {arXiv:2609.12541},
  year = {2026}
}

@misc{li2026roboharness,
  author = {Li, Zexi and others},
  title = {\href{https://arxiv.org/abs/2609.29389}{{Robo-Harness K1}: Harnessing Robot-Use Agents via Perception Augmentation}},
  howpublished = {arXiv:2609.29389},
  year = {2026}
}

@inproceedings{xia2026habitat,
  author = {Xia, Ziyuan and others},
  title = {\href{https://doi.org/10.1007/978-3-032-37556-8_17}{{Habitat-GS}: A High-Fidelity Navigation Simulator with Dynamic Gaussian Splatting}},
  booktitle = {European Conference on Computer Vision},
  pages = {306--323},
  year = {2026},
  organization = {Springer}
}

@misc{guo2026fastrua,
  author = {Guo, Yanjiang and others},
  title = {\href{https://arxiv.org/abs/2612.06021}{{Fast-RUA}: Post-Training a Real-Time Robot-Use Agent}},
  howpublished = {arXiv:2612.06021},
  year = {2026}
}

@misc{si2026pyrualean,
  author = {Si, Ruiyang and others},
  title = {\href{https://arxiv.org/abs/2610.01939}{Fewer Tokens, Better Action: {GPT}-6 Astra Robot Agents with 14\% Higher Success Rate but 65\% Fewer Tokens}},
  howpublished = {arXiv:2610.01939},
  year = {2026}
}

@misc{si2026pyruacoder,
  author = {Si, Ruiyang and others},
  title = {\href{https://arxiv.org/abs/2612.17172}{{PyRUA-Coder 1.0}: Towards a Real-Time Open-World Robot-Use Agent}},
  howpublished = {arXiv:2612.17172},
  year = {2026}
}

@misc{dagroup2026pyruaskydive,
  author = {{DAGroup-PKU}},
  title = {\href{https://github.com/DAGroup-PKU/PyRUA-Lean/tree/Skydive}{{PyRUA-Skydive}}},
  howpublished = {GitHub repository},
  year = {2026}
}

@misc{zhang2026pyruaduplex,
  author = {Zhang, Yintianrun and others},
  title = {\href{https://dagroup-pku.github.io/pyrua-duplex/}{{PyRUA-Duplex}}},
  howpublished = {Research preview, DAGroup, Peking University},
  year = {2026}
}

@misc{yao2026streamrua,
  author = {Yao, Lin and others},
  title = {\href{https://arxiv.org/abs/2612.26902}{{StreamRUA}: Full-Duplex Streaming Robot-Use Agents}},
  howpublished = {arXiv:2612.26902},
  year = {2026}
}

\end{document}